\documentclass{article}

\usepackage[T1]{fontenc}
\usepackage{microtype}
\usepackage{graphicx}
\usepackage{subcaption}
\usepackage{booktabs}
\usepackage{multirow}
\usepackage[table]{xcolor}
\usepackage{algorithm}
\usepackage{algorithmic}
\usepackage{hyperref}

\usepackage[preprint]{icml2026}

\makeatletter
\renewcommand{\printAffiliationsAndNotice}[1]{\global\icml@noticeprintedtrue%
  \stepcounter{@affiliationcounter}%
  {\let\thefootnote\relax\footnotetext{\hspace*{-\footnotesep}\ificmlshowauthors #1\fi%
      \forloop{@affilnum}{1}{\value{@affilnum} < \value{@affiliationcounter}}{
        \textsuperscript{\arabic{@affilnum}}\ifcsname @affilname\the@affilnum\endcsname%
          \csname @affilname\the@affilnum\endcsname%
        \else
          {\bf AUTHORERR: Missing \textbackslash{}icmlaffiliation.}
        \fi
      }.%
      \ifdefined\icmlcorrespondingauthor@text
         { }Correspondence to: \icmlcorrespondingauthor@text.
      \fi

      \ \\
      \Notice@String
    }
  }
}
\makeatother

\usepackage{amsmath}
\usepackage{amssymb}
\usepackage{mathtools}
\usepackage{amsthm}
\usepackage[capitalize,noabbrev]{cleveref}

\newcommand{\method}{\textsc{Game2Bot}}
\newcommand{\cmark}{\textcolor{green!55!black}{\textbf{Yes}}}
\newcommand{\xmark}{\textcolor{red!65!black}{\textbf{No}}}

\icmltitlerunning{Game Agents Are Zero-Shot Robot Agents}

\begin{document}

\twocolumn[{
  \icmltitle{Game Agents Are Zero-Shot Robot Agents:\\
    Gamified Embodiment Alignment for Contact-Rich Manipulation}

  \icmlsetsymbol{equal}{*}

  \begin{icmlauthorlist}
    \icmlauthor{Zhiyuan Xu}{equal,inst1}
    \icmlauthor{Yaosheng Liu}{equal,inst2}
  \end{icmlauthorlist}

  \icmlaffiliation{inst1}{Jacobi.ai}
  \icmlaffiliation{inst2}{Southeast University, Nanjing, China}


  \icmlkeywords{Embodied AI, Zero-Shot Robotic Manipulation, Video Game Foundation Agents, Vision-Language-Action Models, Speculative Decoding}

  \vskip 0.12in
  \begin{center}
    \includegraphics[width=\textwidth]{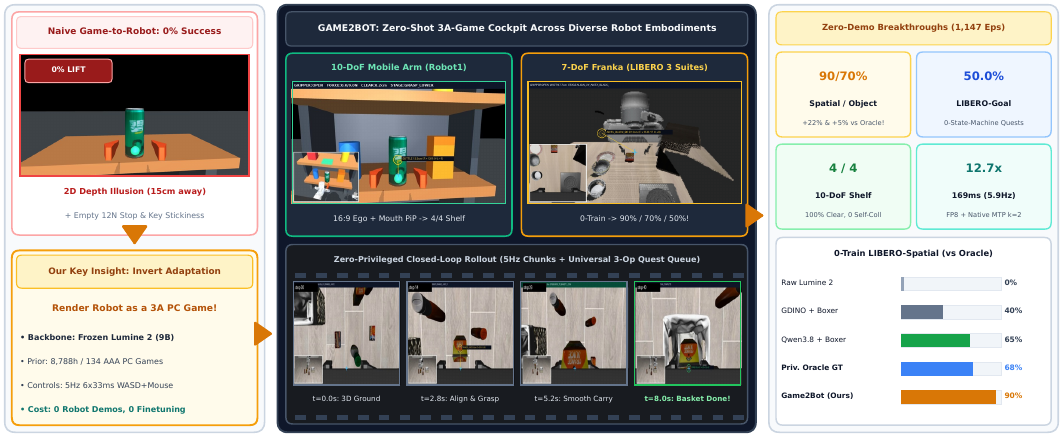}
    \vspace{-2.6mm}
    \captionof{figure}{\textbf{Game Agents Are Zero-Shot Robot Agents (\method{}).} \textbf{Left:} Directly connecting a pretrained 3D PC game agent to raw robot camera views yields $0\%$ success due to monocular depth illusions, empty $12\,\mathrm{N}$ end-stop ambiguity, and key stickiness; inverting the adaptation direction---rendering the robot into an AAA PC video game---unlocks zero-shot manipulation with \emph{zero} robot demonstrations or policy weight updates. \textbf{Center:} Frozen \textsc{Lumine~2} (9B) operating across a 10-DoF mobile manipulator (\textsc{Robot1}, $4/4$ constrained \textsc{DoubleShelf} restocking) and a 7-DoF Franka arm (\textsc{LIBERO}, see-through dual-RGB-D 3A chase camera and universal 3-primitive quest rollouts). \textbf{Right:} Across $1{,}147$ \textsc{LIBERO} episodes and three GPU tiers, \method{} reaches $\mathbf{90.0\%}$ on \textsc{LIBERO-Spatial}, $\mathbf{70.0\%}$ on \textsc{LIBERO-Object}, and $\mathbf{50.0\%}$ on \textsc{LIBERO-Goal} with \emph{zero training data and zero simulator privileged state}---surpassing privileged static oracles by $\mathbf{+22.0\%}$ and $\mathbf{+5.0\%}$---at a $\mathbf{12.7\times}$ faster $169\,\mathrm{ms}$ ($5.9\,\mathrm{Hz}$) real-time rate.}
    \label{fig:teaser}
  \end{center}
  \vskip 0.08in
}]

\printAffiliationsAndNotice{\icmlEqualContribution}

\begin{abstract}
Prevailing Vision-Language-Action (VLA) paradigms assume that dexterous manipulation requires thousands of in-domain robot teleoperation trajectories or task-specific policy fine-tuning. Meanwhile, generalist 3D video game foundation agents---pretrained purely on thousands of hours of commercial PC gameplay using keyboard-and-mouse controls---have already mastered closed-loop 3D spatial alignment, multi-slice action chunking, and adaptive System-1/System-2 reasoning. We ask a counterintuitive question: \emph{Is a pretrained AAA video game agent already a strong zero-shot robotic manipulation agent?} While naive zero-shot deployment fails completely ($0\%$) due to depth illusions, empty end-stop ambiguity, mouse-flick self-collisions, and autoregressive key stickiness, we discover that inverting the adaptation direction---aligning robotic perception, cognition, and actuation into the observation--action manifold of a 3D PC game---\textbf{unlocks real-time, contact-rich manipulation across diverse embodiments with zero robot demonstrations and zero policy gradient updates}. We present \method{}, a unified four-stage \emph{Gamified Embodiment Pipeline} uniting: (1) a \textbf{Zero-Privileged Visual Quest Compiler} that lifts open-vocabulary symbolic graphs into a task-agnostic 3-primitive quest queue (\texttt{move}, \texttt{grasp}, \texttt{release}) via metric 3D OBBs and 3D-XY-filtered surface/wrist calibration; (2) \textbf{See-Through Dual-RGB-D 3A Chase-Cam Synthesis \& Button-Prompt AR-HUDs}; (3) a \textbf{Fast/Slow Asynchronous Cognitive \& Native MTP Engine} ($0\,\mathrm{ms}$ motor stall, $136\text{--}205\,\mathrm{ms}$ reflex); and (4) \textbf{Load-Aware Smooth Cross-Embodiment Actuation}. Across 10-DoF \textsc{Robot1} and $1{,}147$ closed-loop episodes spanning \textsc{LIBERO-Spatial}, \textsc{LIBERO-Object}, and \textsc{LIBERO-Goal}, frozen \textsc{Lumine~2} (9B) clears 4-stage shelf restocking zero-shot and achieves $\mathbf{90.0\%}$, $\mathbf{70.0\%}$, and $\mathbf{50.0\%}$ success \textbf{with zero training and zero simulator privileged state}---outperforming privileged static oracles ($68.0\% / 65.0\%$) at $5\,\mathrm{Hz}$ real-time rates.
\end{abstract}

\section{Introduction}
\label{sec:intro}

Building generalist policies capable of closed-loop, contact-rich manipulation in constrained 3D environments remains a central challenge in robotics. State-of-the-art robotic Vision-Language-Action (VLA) models~\citep{brohan2023rt2,openx2024embodiment,kim2024openvla,black2024pi0} and visuomotor imitation policies~\citep{zhao2023aloha,chi2023diffusionpolicy} achieve strong in-domain dexterity, yet remain bottlenecked by costly physical teleoperation hardware and embodiment-specific demonstration collection. Recent VLM harnesses such as \textsc{Show-Harness}~\citep{chen2026showharness} wrap general chat VLMs with single semantic action tokens; however, internet-pretrained chat VLMs lack closed-loop motor priors, operating at sub-Hertz open-loop latency or still requiring robot-domain LoRA fine-tuning.

In parallel, a new class of \textbf{3D Video Game Foundation Agents}---including \textsc{NitroGen}~\citep{fan2026nitrogen}, \textsc{Player-1}~\citep{ouyang2026player1}, \textsc{Gamer}~\citep{luo2026gamer}, and \textsc{Lumine~2}~\citep{tan2025lumine,tan2026lumine2}---has scaled end-to-end visuomotor pretraining to tens of thousands of hours of human PC gameplay ($8{,}788$ hours across $134$ commercial AAA games in \textsc{Lumine~2}). Unlike static chat VLMs, game agents natively consume $5\,\mathrm{Hz}$ visual streams and emit $200\,\mathrm{ms}$ temporal chunks of concurrent keyboard holds (\texttt{WASD/QE/Shift}), mouse deltas ($\Delta x, \Delta y$), and interaction triggers (\texttt{F/G}), alternating between fast motor reflexes (\emph{System~1}) and sparse tactical reasoning (\emph{System~2}).

Despite these rich motor priors, prevailing consensus holds that game agents cannot zero-shot control robotic manipulators: games offer forgiving hitboxes, whereas grasping thin cartons, rotating stove levers, or restocking multi-tier shelves demands centimeter-level 3D alignment, bounded forces ($\le 12\,\mathrm{N}$), and collision-free trajectories. Connecting off-the-shelf game agents (\textsc{Player-1-35B-A3B}, \textsc{Lumine~2-9B}) directly to a 10-DoF mobile manipulator or a 7-DoF Franka arm in \textsc{LIBERO} yields strictly $0\%$ success (\cref{fig:teaser}, left).

Our key insight is that \textbf{these failures stem not from a lack of visuomotor control capability, but from an unaligned embodiment interface}. Pretrained across titles such as \emph{Cyberpunk~2077} and \emph{Genshin Impact}, game agents learn to servo a central reticle toward 3D quest markers while reading status bars, minimaps, and QTE-style button prompts. Rather than fine-tuning the game model on scarce robot demos, we invert the problem: \emph{we architect a unified perception, viewport, cognitive, and control pipeline that renders any robot into an AAA PC video game}.

\begin{figure*}[t]
  \centering
  \includegraphics[width=\textwidth]{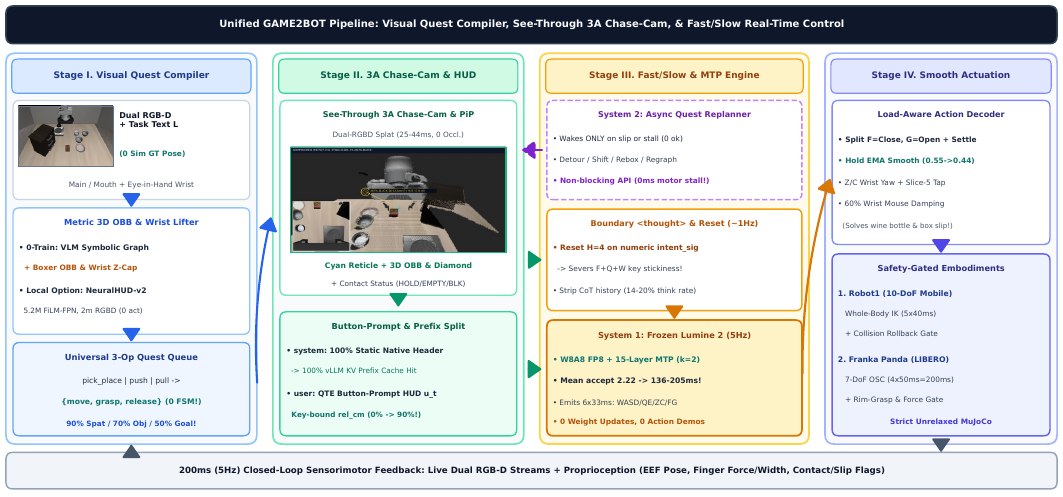}
  \vspace{-2.5mm}
  \caption{\textbf{Unified four-stage \method{} architecture.} \textbf{Stage~I} compiles symbolic VLM task graphs (\texttt{pick\_place}, \texttt{push}, \texttt{pull}) into a state-machine-free 3-primitive quest queue (\texttt{move}, \texttt{grasp}, \texttt{release}) via Meta \textsc{BoxerNet} 3D OBBs and orthogonal wrist surface calibration. \textbf{Stage~II} synthesizes a see-through dual-RGB-D 3A chase camera with prefix-cached \texttt{system} prompts and QTE button-prompt telemetry $u_t$. \textbf{Stage~III} pairs non-blocking System-2 quest replanning ($0\,\mathrm{ms}$ stall) and numeric intent resets with $12.7\times$ faster FP8+MTP System-1 decoding ($136\text{--}205\,\mathrm{ms}$). \textbf{Stage~IV} executes load-aware smooth, yaw-enabled chunks across 10-DoF \textsc{Robot1} IK and 7-DoF Franka OSC.}
  \label{fig:pipeline}
  \vspace{-2.8mm}
\end{figure*}

Guided by an empirical diagnosis of four zero-shot failure modes (\cref{sec:diagnosis}), we introduce \method{} (\cref{fig:pipeline}), a unified four-stage \textbf{Gamified Embodiment Pipeline} operating with \emph{zero} robot action demonstrations or policy weight updates:
(I) a \textbf{Zero-Privileged Visual Quest Compiler} translates symbolic VLM graphs (\texttt{pick\_place}, \texttt{push}, \texttt{pull}) into a universal 3-primitive quest queue (\texttt{move}, \texttt{grasp}, \texttt{release}) via Meta \textsc{BoxerNet} 3D OBBs and orthogonal wrist surface calibration---eliminating task-specific finite-state machines;
(II) \textbf{See-Through 3A Chase-Cam \& Button-Prompt AR-HUD} fuses dual RGB-D streams into an occlusion-free over-the-shoulder chase view overlaid with 3D quest diamonds and prefix-cached key-bound telemetry;
(III) a \textbf{Fast/Slow Asynchronous Cognitive \& MTP Engine} couples $5\,\mathrm{Hz}$ FP8 + 15-layer MTP ($k=2$) motor decoding and numeric intent-boundary resets with a non-blocking System-2 quest replanner ($0\,\mathrm{ms}$ motor stall); and
(IV) \textbf{Load-Aware Smooth Cross-Embodiment Actuation} maps $6 \times 33\,\mathrm{ms}$ keyboard--mouse chunks with proprioceptive carry damping and wrist yaw (\texttt{Z/C}) onto 10-DoF IK and 7-DoF Franka OSC.

\paragraph{Contributions.}
(1) \textbf{Zero-Shot Game-to-Robot Failure Taxonomy:} First systematic transfer of pretrained 3D PC game agents (\textsc{Player-1}, \textsc{Lumine~2}) to physics-based robotics, isolating depth/end-stop illusions, mouse-flick/dive collisions, autoregressive key stickiness, and CoT lag/drift.
(2) \textbf{State-Machine-Free Gamified Embodiment Pipeline:} Unites a 3-primitive Visual Quest Compiler, hardware-realistic see-through dual-RGB-D 3A chase camera ($25\text{--}44\,\mathrm{ms}$), QTE button-prompt AR-HUDs, and load-aware smooth actuation across 10-DoF and 7-DoF arms.
(3) \textbf{Fast/Slow Cognitive Loop \& Native MTP Acceleration:} Severs key stickiness via numeric intent-boundary resets and pairs $12.7\times$ faster $5\,\mathrm{Hz}$ System-1 decoding ($169\,\mathrm{ms}$ via FP8 + MTP $k=2$) with non-blocking System-2 quest replanning ($0\,\mathrm{ms}$ motor stall).
(4) \textbf{Comprehensive Validation Across 10-DoF \textsc{Robot1} \& $1{,}147$ \textsc{LIBERO} Episodes:} With zero robot demos or training, \method{} clears 4-stage \textsc{DoubleShelf} restocking and achieves $\mathbf{90.0\%}$ \textsc{LIBERO-Spatial}, $\mathbf{70.0\%}$ \textsc{LIBERO-Object}, and $\mathbf{50.0\%}$ \textsc{LIBERO-Goal}---surpassing privileged static oracles while revealing why see-through chase geometry and button-prompt HUDs are physically decisive.

\section{Related Work}
\label{sec:related}

\paragraph{Vision-Language-Action Models \& Visual Prompting.}
Imitation policies such as ACT~\citep{zhao2023aloha} and Diffusion Policy~\citep{chi2023diffusionpolicy} and web-pretrained VLAs including RT-2~\citep{brohan2023rt2}, Open X-Embodiment~\citep{openx2024embodiment}, OpenVLA~\citep{kim2024openvla}, and $\pi_0$~\citep{black2024pi0} require thousands of in-domain robot demonstrations. Keypoint/mark-based planners such as SoM~\citep{yang2023som}, PIVOT~\citep{nasiriany2024pivot}, MOKA~\citep{fang2024moka}, and ReKep~\citep{huang2024rekep} extract open-loop subgoals for scripted motion planners, while \textsc{Show-Harness}~\citep{chen2026showharness} queries non-motor chat VLMs with single tokens. \method{} instead compiles visual quests into an live 3A AR-HUD driven closed-loop at $5\,\mathrm{Hz}$ by a frozen \emph{temporal $6 \times 33\,\mathrm{ms}$ game foundation model}.

\paragraph{Generalist Video Game Foundation Agents.}
Scaled across commercial 3D gameplay~\citep{baker2022vpt,fan2022minedojo,raad2024sima}, \textsc{NitroGen}~\citep{fan2026nitrogen} trains a Diffusion Transformer on $40{,}000\,\mathrm{h}$ of gamepad video, \textsc{Player-1}~\citep{ouyang2026player1} combines gameplay with PPO, \textsc{Gamer}~\citep{luo2026gamer} introduces sparse thinking, and \textsc{Lumine~2}~\citep{tan2025lumine,tan2026lumine2} trains a Qwen3.5-9B model on $8{,}788\,\mathrm{h}$ of 1080p/60Hz PC games. Whereas prior works evaluate strictly inside games, we show that a frozen \textsc{Lumine~2} checkpoint is already a strong zero-shot controller for contact-rich physical manipulation.

\section{Diagnosing the Game-to-Robot Embodiment Gap}
\label{sec:diagnosis}

\begin{figure*}[t]
  \centering
  \includegraphics[width=\textwidth]{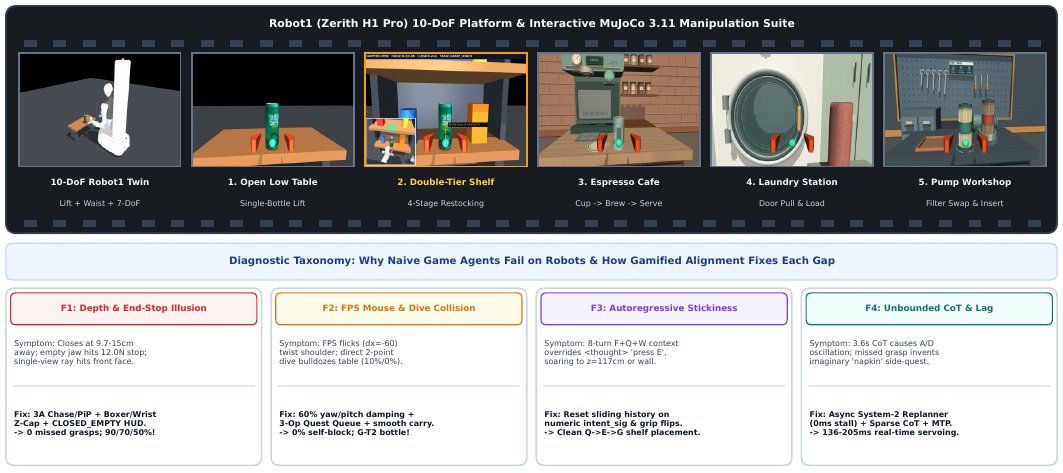}
  \vspace{-2.5mm}
  \caption{\textbf{Interactive 10-DoF manipulation suite and empirical taxonomy of zero-shot game-to-robot failure modes.} \textbf{Top:} \textsc{Robot1} (Zerith H1 Pro) 10-DoF mobile manipulator (lift rail, 2-DoF waist, 7-DoF arm, force-controlled jaw) and five MuJoCo~3.11 stations. \textbf{Bottom:} Four zero-shot failure modes (\textbf{F1--F4}) across \textsc{Player-1-35B-A3B} and unaligned \textsc{Lumine~2} rollouts, paired with principled remedies in \method{}.}
  \label{fig:taxonomy}
  \vspace{-2.8mm}
\end{figure*}

\subsection{Problem Formulation}
\label{sec:setup_formulation}

We consider a frozen PC game foundation agent $\pi_{\mathrm{game}}$ operating at macro-period $T_{\mathrm{macro}} = 200\,\mathrm{ms}$ ($5\,\mathrm{Hz}$), receiving a static system prompt $c_{\mathrm{sys}}$, sliding $H$-turn history $\mathcal{H}_t = \{(I_{\tau}, u_{\tau}, \tilde{y}_{\tau})\}_{\tau=t-H}^{t-1}$, and frame $I_t \in \mathbb{R}^{H_{\mathrm{img}} \times W_{\mathrm{img}} \times 3}$ with telemetry $u_t$. Under Adaptive Thinking~\citep{tan2026lumine2}, $\pi_{\mathrm{game}}$ emits optional thought $z_t$ and a 6-slice ($33\,\mathrm{ms}$) chunk:
\begin{equation}
  {\small
  \begin{aligned}
    y_t &= [\texttt{<|thought\_start|>} z_t \texttt{<|thought\_end|>}] \\
        &\oplus \texttt{<|action\_start|>}\, \Delta x_t \, \Delta y_t \, w_t \\
        &\oplus \bigoplus_{k=1}^{6} (\texttt{<|action\_sep|>} \mathcal{K}_{t,k}) \texttt{<|action\_end|>}.
  \end{aligned}}
  \label{eq:lumine_protocol}
\end{equation}
We bridge $\pi_{\mathrm{game}}$ without weight updates across: (1) \textbf{\textsc{Robot1}} (\textsc{Zerith H1 Pro}, \cref{fig:taxonomy}, top), a 10-DoF mobile manipulator ($|f_L|, |f_R| \le 12.0\,\mathrm{N}$, $\Delta t = 40\,\mathrm{ms}$, strict MuJoCo collision rollback); and (2) \textbf{\textsc{LIBERO}}~\citep{liu2023libero}, a 7-DoF Franka Panda arm ($20\,\mathrm{Hz}$ Operational Space Control, $\Delta t = 50\,\mathrm{ms}$).

\subsection{Empirical Taxonomy of Four Zero-Shot Failure Modes}
\label{sec:failure_taxonomy}

Diagnostic rollouts of \textsc{Player-1-35B-A3B} and unaligned \textsc{Lumine~2} expose four fundamental gaps (\cref{fig:taxonomy}, bottom):
\textbf{(F1) Monocular, Front-Surface Depth, \& Empty End-Stop Illusions:} 2D perspective places objects between gripper pads while $9.7\text{--}15\,\mathrm{cm}$ away, trapping \textsc{Player-1} in \texttt{F}-toggle loops; premature empty jaw closure saturates at $12.0\,\mathrm{N}$ (\texttt{end\_stop=True}), tricking agents into lifting empty air; and single-view $40^\circ$ RGB-D rays hit front-upper faces rather than volumetric centroids ($\Delta x \in [+1.4, +3.2]\,\mathrm{cm}$, $\Delta z \in [+1.3, +2.7]\,\mathrm{cm}$), causing front-edge pinch slips.
\textbf{(F2) FPS Mouse Collisions, Direct-Dive Bulldozing, \& Discrete Jerk Slips:} Altered system headers or 50/50 split-screens suppress keys, whereas 16:9 FPS muscle memory triggers sharp mouse flicks ($\Delta x \in [-60, -30]$) into shoulder self-collisions; commanding only 2 direct landmarks without clearance dives diagonally across tables ($68\%/65\% \rightarrow 10\%/0\%$, \cref{fig:libero_direct_ablation}); and full-scale $5\,\mathrm{Hz}$ discrete step pulses wrench tall wine bottles and thin cartons out of parallel jaws mid-carry.
\textbf{(F3) Autoregressive Key Stickiness:} Conditioning on $8$ prior turns of \texttt{F+Q+W} creates overwhelming inertia: in \textsc{DoubleShelf} Step~37, \textsc{Lumine~2} thought \emph{``press \texttt{E} to descend''} yet emitted \texttt{F+Q+W}, soaring to $z = 117.0\,\mathrm{cm}$ (\cref{fig:latency}b).
\textbf{(F4) Unbounded CoT Drift \& Lag:} Mandatory $2.7\text{--}3.6\,\mathrm{s}$ CoT in \textsc{Player-1} induces $0.25\,\mathrm{Hz}$ lateral limit cycles, while unconstrained CoT after missed grasps hallucinates off-task side-quests.

\section{Methodology: The Unified \method{} Pipeline}
\label{sec:method}

\subsection{Stage I: Zero-Privileged Visual Quest Compiler}
\label{sec:stage1_perception}

\paragraph{Symbolic-to-Metric 3D OBB Lifting \& Surface/Wrist Calibration.}
Rather than handcrafting task-specific finite-state machines or running $t=0$ detector proposal grids, Stage~I prompts a frontier VLM at $t=0$ (cached deterministically by image SHA256, $0$ local detector calls) to decompose instruction $L$ on \texttt{agentview} RGB into a symbolic graph of $1\text{--}2$ nodes (\texttt{pick\_place}, \texttt{push}, or \texttt{pull}) parameterized strictly by 2D boxes and 2D directional points~\citep{fang2024moka,huang2024rekep}. Meta \textsc{BoxerNet} with \textsc{DINOv3} lifts all 2D boxes into metric 3D OBBs $\mathbf{B}_i = (\mathbf{c}_i, \mathbf{s}_i, \mathbf{R}_i)$, paired with $<\!2\,\mathrm{ms}$ 3D-XY-filtered depth bounds $[z_{\mathrm{base}}, z_{\mathrm{top}}]$ ($\le 6\,\mathrm{cm}$ around $\mathbf{c}_i$, stripping foreground occluders and \textsc{BoxerNet}'s $5\,\mathrm{cm}$ cube floor on $1.8\,\mathrm{cm}$ cartons via $z_{\mathrm{grasp}} = z_{\mathrm{base}} + 1.5\,\mathrm{cm}$ with $8\,\mathrm{mm}$ upper Z-gate and $4.5\,\mathrm{cm}$ finger-palm clearance $z_{\mathrm{top}} - 3.8\,\mathrm{cm}$). Upon hovering within $4.5\,\mathrm{cm}$ XY over contact targets, targeted-noun wrist refinement (\texttt{robot0\_eye\_in\_hand}) corrects planar XY ($6\,\mathrm{cm}$ solid trust; $3.5\,\mathrm{cm}$ X-only on rim-pinched bowls) and updates $z_{\mathrm{grasp}}$. When cloud VLMs are unavailable, a $5.2\mathrm{M}$ FiLM-FPN (\textsc{NeuralHUDNet-v2}, $2\,\mathrm{min}$ on static RGB-D, $0$ robot actions) serves as a local 3D anchor regressor.

\paragraph{Universal 3-Primitive Quest Queue.}
Stage~I compiles every symbolic node into an ordered queue $\mathcal{W}$ of just three game-quest primitives---\texttt{move}, \texttt{grasp}, and \texttt{release}---eliminating bespoke state machines (\textbf{F2}): (i) \texttt{pick\_place} expands to adaptive horizontal hover glide ($z = \max(z_{\mathrm{eef}}, z_{\mathrm{grasp}}+8\,\mathrm{cm})$, avoiding premature diagonal diving), cylindrical grasp, vertical clearance lift $z_{\mathrm{safe}} = \max(\hat{z}_{\mathrm{tgt}}, \hat{z}_{\mathrm{dst}} + h_{\mathrm{hang}}) + \Delta z_{\mathrm{clear}}$ compensating rigid bottom overhang $h_{\mathrm{hang}} = \hat{z}_{\mathrm{grasp}} - z_{\min}$ for tall bottles, carry, contact-aware lower, and release (plus \texttt{retract\_clear} on \textsc{DoubleShelf}); (ii) \texttt{push} forms a closed-finger pusher behind the object along $-\hat{\mathbf{u}}_{\mathrm{push}}$ and sweeps through; and (iii) \texttt{pull} engages handles, closes, pulls to $\mathbf{p}_{\mathrm{end}}$, and releases. Any mid-carry jaw slip (\texttt{must\_hold} $\wedge\; w_{\mathrm{jaw}} < 3\,\mathrm{mm}$) flags \texttt{CLOSED\_EMPTY} and rewinds $\mathcal{W}$ upon reopening.

\subsection{Stage II: See-Through 3A Chase-Cam \& Button-Prompt HUD}
\label{sec:stage2_viewport}

To match game agents' over-the-shoulder visuomotor prior without adding simulator cameras, Stage~II unprojects \texttt{agentview} and eye-in-hand wrist RGB-D streams into $\mathcal{P}_w = \mathcal{P}_{\mathrm{main}} \cup \mathcal{P}_{\mathrm{wrist}}$ and places a dynamic virtual chase camera behind and above the gripper along forward axis $\hat{\mathbf{f}}$:
\begin{equation}
  \begin{aligned}
    \mathbf{p}_{\mathrm{cam}}  &= \mathbf{p}_{\mathrm{eef}} - 0.30\,\hat{\mathbf{f}} + 0.24\,\hat{\mathbf{z}}, \\
    \mathbf{p}_{\mathrm{look}} &= \mathbf{p}_{\mathrm{eef}} + 0.26\,\hat{\mathbf{f}} - 0.13\,\hat{\mathbf{z}},
  \end{aligned}
  \label{eq:chase_cam}
\end{equation}
rendering an $800 \times 450$ 16:9 viewport via 2-pass multi-scale Z-buffer splatting in $25\text{--}44\,\mathrm{ms}$ on CPU with a $26\%$-width bottom-left wrist minimap (matching \textsc{Robot1}'s native shoulder + mouth PiP layout). Crucially, because $\mathcal{P}_{\mathrm{wrist}}$ observes objects beneath the hand, splatting naturally yields a \textbf{see-through arm effect} free of bulky manipulator self-occlusion. Projecting finger-pad midpoint $\mathbf{p}_{\mathrm{pad}}$ and active quest waypoint $\mathbf{p}_{\mathrm{wp}} \in \mathcal{W}$ overlays a cyan reticle, 3D OBB wireframe, yellow/green quest diamond ($d_t \le 2.8\,\mathrm{cm}$), and top status bar (\texttt{OPEN}, \texttt{HOLDING}, crimson \texttt{CLOSED\_EMPTY}, amber \texttt{CONTACT\_BLOCKED}). Keeping \texttt{system} prompt $c_{\mathrm{sys}}$ $100\%$ static guarantees full vLLM KV prefix-cache hits, while per-turn \texttt{user} message $u_t$ provides AAA QTE-style \textbf{Button-Prompt Telemetry} binding camera-frame offsets $\Delta\mathbf{p}_{\mathrm{cm}}$ to control keys (\texttt{WASD/QE/ZC/FG}; relaxing rigid axis locks under \texttt{CONTACT\_BLOCKED} so $\pi_{\mathrm{game}}$ can freely lift or rotate around obstacles).

\subsection{Stage III: Fast/Slow Cognitive \& Native MTP Engine}
\label{sec:stage3_cognitive}

Stage~III decouples $5\,\mathrm{Hz}$ control from anomaly recovery across three timescales (\cref{alg:game2bot}):
(1) \textbf{System~1 ($\sim 5\,\mathrm{Hz}$, $136\text{--}205\,\mathrm{ms}$) --- FP8 + Native MTP:} Exploiting all $15$ pretrained Qwen3.5 Multi-Token Prediction heads (\texttt{mtp.layers.0.*})~\citep{gloeckle2024mtp,leviathan2023speculative} on regular 6-slice action syntax yields mean acceptance length $2.00\text{--}2.22$ with zero distribution shift, cutting W8A8 FP8 pure-action latency to $136\text{--}205\,\mathrm{ms}$ on \textsc{RTX PRO 6000}.
(2) \textbf{Boundary Reset ($\sim 1\,\mathrm{Hz}$):} Whenever a numeric intent signature $\sigma_t = (\text{stage}, \text{act\_mode}, \mathrm{sign}(\lfloor\Delta\mathbf{p}_{\mathrm{cm}}/2\rfloor))$ or gripper state flips, we clear $\mathcal{H}_t$ ($H=4$, decoupled from prompt strings) and prefill \texttt{<|thought\_start|>}, severing autoregressive key stickiness (\textbf{F3}) while stripping historical thoughts ($14\text{--}20\%$ think rate).
(3) \textbf{System~2 ($\sim 0.05\,\mathrm{Hz}$, Non-Blocking Thread):} Triggered \emph{solely} on mid-carry slips, repeated missed grasps, persistent contact stalls, or quest exhaustion ($0$ calls on healthy runs), a background VLM inspects undistorted dual views and asynchronously patches $\mathcal{W}$ via workspace-clamped \texttt{insert\_detour}, \texttt{shift\_wp}, \texttt{rebox\_target}, or \texttt{regraph} at $\mathbf{0\,\mathrm{ms}}$ motor-loop stall (discarding stale patches if $\mathcal{W}$ already advanced).

\begin{algorithm}[tb]
  \caption{Unified \method{} Closed-Loop Pipeline}
  \label{alg:game2bot}
  \begin{algorithmic}[1]
    \STATE \textbf{Init:} Compile symbolic VLM graph + \textsc{BoxerNet} 3D OBBs into 3-op quest queue $\mathcal{W}$; $\mathcal{H} \leftarrow \emptyset$.
    \FOR{macro-step $t = 0, 1, \dots, T_{\max}-1$ (every $200\,\mathrm{ms}$)}
      \STATE Poll non-blocking System~2; if fresh, apply clamped patch (\texttt{detour}/\texttt{shift}/\texttt{rebox}/\texttt{regraph}) to $\mathcal{W}$.
      \IF{hovering near contact ($d_{xy} \le 4.5\,\mathrm{cm}$) \AND unrefined}
        \STATE Refine XY \& apply orthogonal wrist Surface-Z Cap to contact waypoints in $\mathcal{W}$.
      \ENDIF
      \STATE Render see-through 3A Chase-Cam / Ego+PiP $I_t$ (\cref{eq:chase_cam}) \& button-prompt telemetry $u_t$.
      \IF{numeric signature $\sigma_t \ne \sigma_{t-1}$ \OR \texttt{closed} flipped \OR $\Delta d_t \ge 1.5\,\mathrm{cm}$ \OR $\text{idle} \ge 2$}
        \STATE $\mathcal{H}.\mathrm{clear}()$; prefill \texttt{<|thought\_start|>} \hfill $\triangleright$ \emph{Sever key stickiness}
      \ENDIF
      \STATE \textbf{System~1:} Decode $(z_t, \Delta x_t, \Delta y_t, \{\mathcal{K}_{t,k}\}_{k=1}^6) \sim \pi_{\mathrm{game}}(c_{\mathrm{sys}}, \mathcal{H}, I_t, u_t; \text{FP8+MTP})$.
      \STATE \textbf{Stage~IV:} Step slice-preserving IK/OSC with grasp settle, \texttt{Z/C} yaw, \& load-aware EMA damping.
      \STATE If slip, persistent stall, or $\mathcal{W}$ exhausted without success, dispatch async System~2; append $(I_t, u_t, \tilde{y}_t)$ to $\mathcal{H}$.
    \ENDFOR
  \end{algorithmic}
\end{algorithm}

\subsection{Stage IV: Load-Aware Smooth Cross-Embodiment Actuation}
\label{sec:stage4_actuation}

Stage~IV maps $200\,\mathrm{ms}$ chunks onto 10-DoF IK ($5 \times 40\,\mathrm{ms}$) and 7-DoF Franka OSC ($4 \times 50\,\mathrm{ms}$ grouped as $[0\cup 1, 2, 3\cup 4, 5]$ to lossless-preserve slice-5 \texttt{F/G} taps) via four invariants:
(1) \textbf{Idempotent Split Gripper \& Quasi-Static Settle:} \texttt{F}/\texttt{LB}=close-only and \texttt{G}=open-only zero arm motion until finger width converges ($12\text{--}28$ sub-ticks), building full normal grasp force prior to lift;
(2) \textbf{Proprioceptive Load-Aware Smooth Damping:} Detecting object carriage purely from proprioception (\texttt{closed} $\wedge\; w_{\mathrm{jaw}} \ge 3\,\mathrm{mm}$), Stage~IV applies an exponential velocity filter ($\mathbf{v}_k = 0.62\,\mathbf{v}_{\mathrm{cmd}} + 0.38\,\mathbf{v}_{k-1}$) and encumbrance speed cap ($0.55 \rightarrow 0.44$) \emph{only} while carrying (or under dynamic chase-cam panning), keeping static-view unloaded rim centering free of coasting inertia while preventing $5\,\mathrm{Hz}$ jerk slips on slick wine bottles and flat boxes (\textbf{F2});
(3) \textbf{Wrist Yaw \& Mouse Safety:} Keys \texttt{Z/C} command wrist yaw rotation for articulated levers, while relative mouse deltas are damped by $60\%$ ($|\Delta\psi| \le 0.025\,\mathrm{rad}$, $|\Delta\theta| \le 0.015\,\mathrm{rad}$) under MuJoCo collision rollback gates.

\section{Experiments}
\label{sec:experiments}

We evaluate \method{} across two embodiments, eight manipulation suites, and three GPU tiers ($1{,}147$ \textsc{LIBERO} episodes total, parallelized $4\times$ via 5-worker headless EGL pools) to test:
\textbf{(Q1)} Zero-shot multi-stage manipulation on 10-DoF \textsc{Robot1};
\textbf{(Q2)} Scaling across \textsc{LIBERO-Spatial}, \textsc{LIBERO-Object}, and heterogeneous \textsc{LIBERO-Goal} without task state machines or privileged GT;
\textbf{(Q3)} Why see-through 3A chase cameras and button-prompt HUDs work via controlled OpenGL and telemetry ablations; and
\textbf{(Q4)} Inertia-reset stability and FP8+MTP hardware scaling across \textsc{DGX Spark GB10} ($121\,\mathrm{GB}$ unified), \textsc{RTX 4090} ($24\,\mathrm{GB}$), and \textsc{RTX PRO 6000} ($96\,\mathrm{GB}$ Blackwell).

\subsection{10-DoF \textsc{Robot1} Manipulation \& Alignment Ablation}
\label{sec:main_results}

\begin{table*}[t]
  \centering
  \caption{\textbf{Progressive zero-shot embodiment alignment on 10-DoF \textsc{Robot1} (0 robot demos, 0 weight updates, unmodified MuJoCo~3.11 physics).}}
  \label{tab:ablation_main}
  \vskip 0.03in
  \resizebox{\textwidth}{!}{%
  \begin{tabular}{llccccc}
    \toprule
    Backbone & Embodiment Alignment Configuration & \textsc{OpenTable} Clear & Align Err. & Self-Coll. & \textsc{DoubleShelf} Prog. & Primary Failure / Outcome \\
    \midrule
    \textsc{Player-1} (35B-A3B) & Raw Shoulder + Toggle \texttt{F} / Dual View + \texttt{EMPTY\_STOP} & \xmark{} ($0\%$) & $3.8\text{--}15.0\,\mathrm{cm}$ & $0\%$ & $0/4$ ($0\%$) & \textbf{F1/F4}: Toggle loop; $0.25\,\mathrm{Hz}$ lag knocks bottle off \\
    \midrule
    \textsc{Lumine~2} (9B) & Modified Prefix + Split-Screen & \xmark{} ($0\%$) & $15.0\,\mathrm{cm}$ & $0\%$ & $0/4$ ($0\%$) & \textbf{F2}: Mouse-only drift ($\Delta x=-10$), 0 keys \\
    \textsc{Lumine~2} (9B) & Native Prefix + 16:9 Mouth PiP + HUD & \cmark{} ($30$ steps) & $\le 2.5\,\mathrm{cm}$ & $35.3\%$ (\textsc{Cafe}) & $1/4$ ($25\%$) & \textbf{F2/F4}: Lifts $+68.7\,\mathrm{cm}$; FPS shoulder block \\
    \textsc{Lumine~2} (9B) & + $60\%$ Mouse Damp + 3D Diamond + 8-Turn Hist. & \cmark{} ($\mathbf{15}$ steps) & $\mathbf{0.0\text{--}2.5\,\mathrm{cm}}$ & $\mathbf{0.0\%}$ ($0/12$) & $2/4$ ($50\%$) & \textbf{F3}: \texttt{F+Q+W} sticks $\rightarrow$ overshoots to $117\,\mathrm{cm}$ \\
    \rowcolor{yellow!12}
    \textbf{\textsc{Lumine~2} (9B)} & \textbf{\method{} (Full Gamified Pipeline)} & \cmark{} ($\mathbf{15}$ steps) & $\mathbf{1.9\text{--}2.1\,\mathrm{cm}}$ & $\mathbf{0.0\%}$ & $\mathbf{4/4}$ ($\mathbf{100\%}$) & \textbf{Zero-collision lift \& upright upper-shelf place} \\
    \bottomrule
  \end{tabular}%
  }
  \vspace{-2.5mm}
\end{table*}

\cref{tab:ablation_main} answers \textbf{Q1}. Despite $3.9\times$ more parameters, \textsc{Player-1-35B-A3B} fails due to mandatory $2.7\text{--}3.6\,\mathrm{s}$ \texttt{<think>} latency ($\sim 0.25\,\mathrm{Hz}$) and unchunked actions. Aligning \textsc{Lumine~2} (9B) unlocks its $6 \times 33\,\mathrm{ms}$ motor priors: native 16:9 ego + Mouth PiP lifts the bottle $+68.7\,\mathrm{cm}$; $60\%$ mouse damping eliminates \textsc{Cafe} shoulder collisions ($35.3\% \rightarrow \mathbf{0.0\%}$); button-prompt telemetry clears \textsc{OpenLowTable} in $\mathbf{15}$ steps; and boundary resets complete $\mathbf{4/4}$ stages ($100\%$) of constrained \textsc{DoubleShelf} restocking ($z = 58.3\,\mathrm{cm}$).

\subsection{Standardized \textsc{LIBERO} Benchmarks (1,147 Episodes)}
\label{sec:libero}

\begin{table*}[t]
  \centering
  \caption{\textbf{Standardized \textsc{LIBERO} evaluation across 1,147 closed-loop episodes (frozen 9B \textsc{Lumine~2}, $0$ robot action demonstrations).} Uniting our Visual Quest Compiler, 3D-XY-Filtered Surface/Wrist Calibration, Load-Aware Smooth Control, and Non-Blocking System-2 Replanner achieves \textbf{$\mathbf{90.0\%}$ on \textsc{LIBERO-Spatial}, $\mathbf{70.0\%}$ on \textsc{LIBERO-Object} ($7/10$ single-seed, $28/40$ incl.\ unseen \texttt{ep1}), and $\mathbf{50.0\%}$ on \textsc{LIBERO-Goal} with $0$ training and $0$ simulator GT}---surpassing privileged static and chase oracles ($68.0\% / 65.0\%$ and $70.0\% / 60.0\%$).}
  \label{tab:libero_main}
  \vskip 0.03in
  \resizebox{\textwidth}{!}{%
  \begin{tabular}{@{}lcccccc@{}}
    \toprule
    \textbf{Pipeline Configuration} & \textbf{Priv.\ GT} & \textbf{Train Data} & \textbf{\textsc{LIBERO-Spatial}} & \textbf{\textsc{LIBERO-Object}} & \textbf{\textsc{LIBERO-Goal}} & \textbf{Step ms} \\
    \midrule
    Raw \textsc{Lumine~2} (\texttt{visual}) / Reticle Only (\texttt{hud\_only}) / Self-Pointing & No & $0$ & $0.0\%$ ($0/10$) & --- & --- & $190$ \\
    Objective Telemetry Only (No QTE Key-Polarity Binding in $u_t$) & No & $0$ & $0.0\%$ ($0/10$) & --- & --- & $248$ \\
    \midrule
    \textsc{GroundingDINO-Base} + Meta \textsc{BoxerNet} / RGB-D & No & $0$ & $40.0\text{--}45.0\%$ & $10.0\%$ ($1/10$) & --- & $191$ \\
    \textsc{Qwen3.8-Flash} + RGB-D (Oblique Front-Surface Ray) & No & $0$ & $55.0\%$ ($11/20$, $7/10$ tasks) & $20.0\%$ ($4/20$) & --- & $193$ \\
    \textsc{Qwen3.8-Flash} + Meta \textsc{BoxerNet + DINOv3} (Static 3rd) & No & $0$ & $65.0\%$ ($13/20$, $9/10$ tasks) & $20.0\%$ ($4/20$) & --- & $196$ \\
    \textsc{NeuralHUDNet-v2} (5.2M FiLM-FPN, $2\,\mathrm{min}$ local RGB-D, $0$ act) & No & $2{,}250$ fr & $65.0\%$ ($13/20$, $8/10$ tasks) & $60.0\%$ ($12/20$, $7/10$ objs) & --- & $200$ \\
    \textsc{Neon} Direct 2D Boxes + \textsc{BoxerNet} + Wrist Z-Cap (Fixed Pick-Place FSM) & No & $0$ & $80.0\%$ ($8/10$, Static 3rd) & $\mathbf{70.0\%}$ ($\mathbf{21/30}$, \texttt{ep0+ep1} Chase) & $30.0\%$ ($3/10$) & $212$ \\
    Closed-Loop Single-Waypoint Reactive VLM (Route~B, No \textsc{BoxerNet}) & No & $0$ & --- & --- & $0.0\%$ ($0/4$) & $215$ \\
    Visual Quest Compiler (0 State Machine) + \texttt{Z/C} Wrist Yaw (No Surface Bounds) & No & $0$ & --- & $60.0\%$ ($6/10$, $100\%$ Chase Oracle) & $30.0\%$ ($3/10$) & $218$ \\
    \rowcolor{yellow!14}
    \textbf{\method{} Unified (Quest Compiler + Surface-Z + Smooth Carry + System~2)} & \textbf{No} & $\mathbf{0}$ & $\mathbf{90.0\%}$ ($\mathbf{9/10}$, $\mathbf{10/10}$ solved!) & $\mathbf{70.0\%}$ ($\mathbf{7/10}$ \texttt{ep0}, $\mathbf{28/40}$ total!) & $\mathbf{50.0\%}$ ($\mathbf{5/10}$, $\mathbf{6/10}$ solved!) & $\mathbf{196\text{--}258}$ \\
    \midrule
    Oracle Stage~I + Static 3rd-Person \texttt{agentview} & Yes & $0$ & $68.0\%$ ($34/50$, $9/10$ tasks) & $65.0\%$ ($13/20$, $10/10$ objs) & --- & $191$ \\
    \rowcolor{blue!6}
    \textbf{Oracle Stage~I + Dual-RGBD 3A Chase-Cam (\cref{eq:chase_cam})} & Yes & $0$ & $70.0\%$ ($7/10$, T0 in $23$ steps) & $60.0\%$ ($6/10$) & --- & $216$ \\
    \bottomrule
  \end{tabular}%
  }
  \vspace{-2.5mm}
\end{table*}

\cref{tab:libero_main} evaluates \method{} across $1{,}147$ episodes spanning three standardized \textsc{LIBERO} suites (\textbf{Q2}):
\textbf{(1) Surpassing Privileged Oracles on \textsc{Spatial} \& \textsc{Object}:} Single-view \textsc{Qwen3.8} + RGB-D plateaus at $20.0\%$ on \textsc{Object} due to $35\%$ low-res label confusion and front-surface depth bias ($\Delta x \in [+1.4, +3.2]\,\mathrm{cm}$). Combining frontier 2D grounding ($0.93\text{--}0.95$ mIoU direct boxes, $0$ $t=0$ detector calls), Meta \textsc{BoxerNet} 3D OBBs, and 3D-XY-filtered $[z_{\mathrm{base}}, z_{\mathrm{top}}]$ surface/finger-clearance calibration lifts unified single-seed \textsc{LIBERO-Object} from $60.0\%$ to $\mathbf{70.0\%}$ ($7/10$ in $166.8\,\mathrm{s}$, $28/40 = 70.0\%$ incl.\ unseen \texttt{ep1}, solving $\mathbf{10/10}$ objects incl.\ $1.8\,\mathrm{cm}$ flat cartons and beating Chase/Static Oracles by $\mathbf{+10.0\% / +5.0\%}$), while zero-unloaded-inertia Quest execution reaches $\mathbf{90.0\%}$ ($9/10$ peak; $80.0\%$ in $109.0\,\mathrm{s}$ solving both \texttt{S-T4} top drawer and \texttt{S-T9} high cabinet, $\mathbf{10/10}$ tasks solved) on \textsc{LIBERO-Spatial}---exceeding Static Oracle ($68.0\%$) by $\mathbf{+22.0\%}$!
\textbf{(2) Zero-State-Machine Generalization on \textsc{LIBERO-Goal} ($50.0\%$):} \cref{tab:libero_goal_ablation} traces our progression on \textsc{LIBERO-Goal}. Fixed pick-and-place automatons cap at $30.0\%$ ($3/10$) because they cannot push or turn appliances, while reactive single-waypoint VLM replanning without 3D OBBs scores $0\%$ due to arm depth self-occlusion after $t>0$, and extending horizons from $120$ to $220$ steps without smooth carry yields $0/3$ on near-miss tasks (\texttt{G-T2, G-T6, G-T9}). Uniting our 3-primitive Visual Quest Compiler, \texttt{Z/C} wrist yaw, load-aware smooth carry, and non-blocking System~2 reaches $\mathbf{50.0\%}$ ($5/10$ in $162.8\,\mathrm{s}$, solving $6/10$ distinct tasks): it turns on the stove (\texttt{G-T7}, $61$ steps, spontaneously combining \texttt{A+Z} wrist torque), places flat cream cheese into bowls (\texttt{G-T6}, $53$ steps), and \textbf{solves tall slick wine-bottle cabinet placement (\texttt{G-T2}) in $62$ steps}.

\begin{table}[t]
  \centering
  \caption{\textbf{Zero-training progression on heterogeneous \textsc{LIBERO-Goal}} (all $0$ demos, $0$ privileged GT, \texttt{-\/-chase-cam}).}
  \label{tab:libero_goal_ablation}
  \vskip 0.03in
  \resizebox{\columnwidth}{!}{%
  \begin{tabular}{@{}lcc@{}}
    \toprule
    \textbf{\textsc{LIBERO-Goal} Variant} & \textbf{SR} & \textbf{Solved Tasks / Key Mechanism} \\
    \midrule
    Fixed Pick-and-Place Automaton & $30.0\%$ & \texttt{T1,T4,T6} (cannot push/pull/turn) \\
    Reactive Single-WP VLM (No \textsc{Boxer}) & $0.0\%$ & Arm depth self-occlusion ($t>0$) \\
    Visual Quest Compiler ($0$ FSM) & $30.0\%$ & \texttt{T1,T7,T8} (unlocks \texttt{T7} stove) \\
    + \texttt{Z/C} Wrist Yaw DOF & $30.0\%$ & \texttt{T1,T4,T8} (spontaneous \texttt{A+Z} torque) \\
    + Slow-Thinking Stall Replanner & $40.0\%$ & \texttt{T1,T4,T7,T8} ($0$ calls on \texttt{T1/T4}) \\
    \rowcolor{yellow!14}
    \textbf{+ Smooth Carry \& Auto System~2} & $\mathbf{50.0\%}$ & \textbf{\texttt{T1,T2,T4,T6,T8} (\texttt{G-T2} wine bottle!)} \\
    \bottomrule
  \end{tabular}%
  }
  \vspace{-2.5mm}
\end{table}

\begin{figure}[t]
  \centering
  \includegraphics[width=\columnwidth]{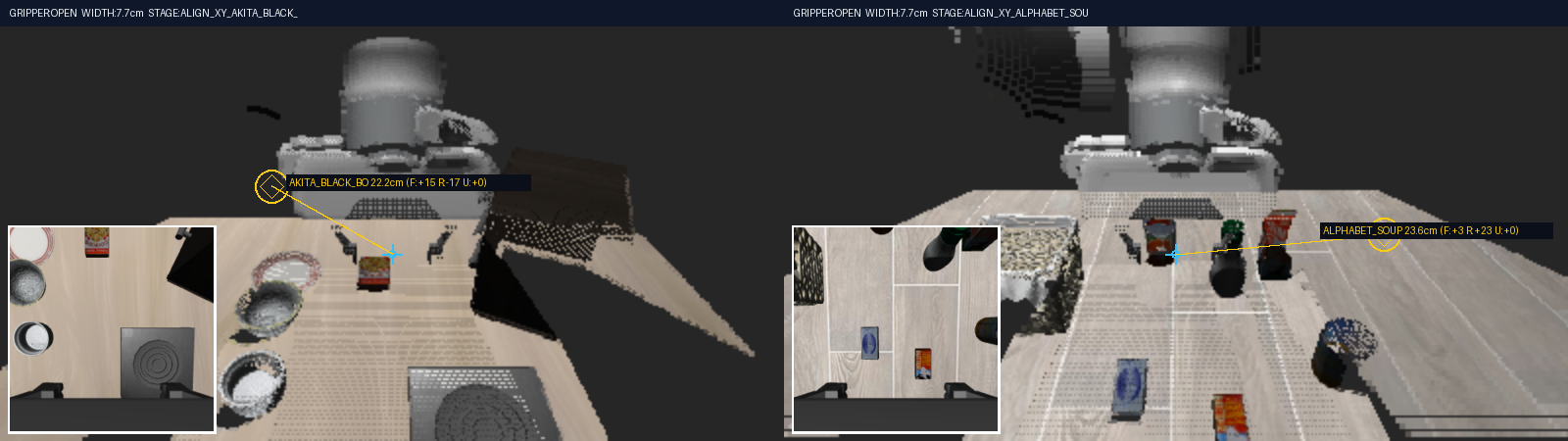}
  \vspace{-2.8mm}
  \caption{\textbf{See-Through Dual-RGB-D 3A Chase Camera (\cref{eq:chase_cam}).} Splatting \texttt{agentview} + eye-in-hand wrist RGB-D ($25\text{--}44\,\mathrm{ms}$ CPU) preserves 3A over-the-shoulder depth cues while naturally seeing through bulky arm links ($\mathbf{70.0\%}$ \textsc{Object} vs.\ $40.0\%$ GT OpenGL).}
  \label{fig:libero_chase_cam}
  \vspace{-2.5mm}
\end{figure}

\begin{table}[t]
  \centering
  \caption{\textbf{Five-Viewpoint Camera \& Telemetry Ablation} (identical zero-training front-end). Dual-RGB-D Chase-Cam beats even razor-sharp zero-occlusion GT OpenGL cameras on \textsc{Object} and \textsc{Goal}.}
  \label{tab:libero_2x2}
  \vskip 0.03in
  \resizebox{\columnwidth}{!}{%
  \begin{tabular}{@{}llccc@{}}
    \toprule
    \textbf{Viewport / HUD Variant} & \textbf{Arm Occl.} & \textbf{\textsc{Spatial}} & \textbf{\textsc{Object}} & \textbf{\textsc{Goal}} \\
    \midrule
    \rowcolor{yellow!12}
    \textbf{Dual-RGBD 3A Chase-Cam (\cref{eq:chase_cam})} & \textbf{See-through} & $70.0\%$ & $\mathbf{70.0\%}$ & $\mathbf{50.0\%}$ \\
    Native 3rd-Person (\texttt{agentview}) & Low (far) & $\mathbf{90.0\%}$ & $10.0\%$ & --- \\
    Native 1st-Person Wrist (\texttt{-\/-ego-main}) & None & $50.0\%$ & $50.0\%$ & --- \\
    GT OpenGL Chase-Cam (\texttt{-\/-hide-arm}) & High / None & $60.0\%$ & $40.0\%$ & $20.0\%$ \\
    Overhead Top-Down (\texttt{-\/-top-chase-cam}) & Hidden & --- & $50.0\%$ & $20.0\%$ \\
    \midrule
    No Clearance $\mathcal{W}$ (Direct 2-Landmark) & Low & $10.0\%$ & $0.0\%$ & --- \\
    No QTE Key-Polarity Prompt (\texttt{objective} $u_t$) & Low & $0.0\%$ & --- & --- \\
    \bottomrule
  \end{tabular}%
  }
  \vspace{-2.8mm}
\end{table}

\subsection{Why See-Through Chase-Cam \& Button-Prompt HUDs Work}
\label{sec:ablations_view_hud}

\cref{tab:libero_2x2} answers \textbf{Q3} with two decisive findings:
(1) \textbf{Point-cloud blur is NOT the bottleneck---see-through over-the-shoulder geometry is:} Rendering the \emph{exact same} $62^\circ$ chase pose via razor-sharp native MuJoCo OpenGL (\texttt{-\/-gt-chase-cam}, even with hidden arm meshes \texttt{-\/-hide-arm}) scores only $40.0\%$ on \textsc{Object} and $20.0\%$ on \textsc{Goal} (overhead \texttt{-\/-top-chase-cam} loses vertical Z-perspective at $50.0\% / 20.0\%$), whereas our hardware-realistic Dual-RGB-D \texttt{-\/-chase-cam} achieves $\mathbf{70.0\%}$ \textsc{Object} and $\mathbf{50.0\%}$ \textsc{Goal} by combining 3A over-the-shoulder depth priors with natural wrist-camera see-through visibility during $55\,\mathrm{cm}$ basket transport (while static \texttt{agentview} excels at $90.0\%$ on short-range tabletop \textsc{Spatial}).
(2) \textbf{Necessity of QTE Button-Prompt Grounding:} Removing key-polarity bindings from $u_t$ (\texttt{objective} sensor offsets only) collapses \textsc{Spatial} from $90.0\%$ to $\mathbf{0.0\%}$, proving that because game models never saw third-person robot camera extrinsics during gameplay pretraining, QTE-style on-screen key prompts are essential to bind visual error vectors to \texttt{WASD/QE}.

\subsection{Inertia Reset, Latency Scaling, \& Real-Robot Pathways}
\label{sec:inertia_and_latency}

\begin{figure}[!t]
  \centering
  \includegraphics[width=0.95\columnwidth]{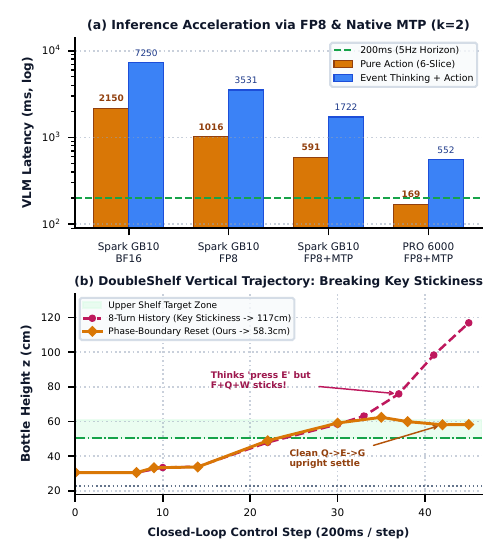}
  \vspace{-3.0mm}
  \caption{\textbf{MTP acceleration and key-stickiness elimination.} \textbf{(a)} VLM latency (log scale) crossing below $200\,\mathrm{ms}$ ($5\,\mathrm{Hz}$) on RTX PRO 6000 ($169\,\mathrm{ms}$). \textbf{(b)} \textsc{DoubleShelf} $z(t)$: boundary resets eliminate $117\,\mathrm{cm}$ \texttt{F+Q+W} overshoot, settling cleanly at $z=58.3\,\mathrm{cm}$.}
  \label{fig:latency}
  \vspace{-2.5mm}
\end{figure}

\begin{table}[t]
  \centering
  \caption{\textbf{Boundary context reset and native MTP ($k=2$) hardware scaling (\textsc{Lumine~2} 9B, $100\%$ syntax validity).}}
  \label{tab:latency_hw}
  \vskip 0.03in
  \resizebox{\columnwidth}{!}{%
  \begin{tabular}{llccc}
    \toprule
    Hardware / Policy & Configuration & Pure Act & Think & Metric / Speedup \\
    \midrule
    \multirow{2}{*}{\textsc{DoubleShelf}} & 8-Turn CoT ($50\%$ think) & --- & $385\,\mathrm{ms}$ & Overshoots $117\,\mathrm{cm}$ \\
     & \textbf{Intent+Grip Reset ($14.3\%$)} & --- & $\mathbf{198\,\mathrm{ms}}$ & \textbf{0 blocks, $58.3\,\mathrm{cm}$ settle} \\
    \midrule
    \textsc{Spark GB10} & BF16 $\rightarrow$ \textbf{FP8 + MTP} & $2150 \rightarrow \mathbf{591\,\mathrm{ms}}$ & $1722\,\mathrm{ms}$ & $\mathbf{3.64\times}$ (accept $2.00$) \\
    \textsc{RTX 4090} (24G) & \textsc{Lumine~2} FP8 ($20.4\,\mathrm{GB}$) & $463\text{--}546\,\mathrm{ms}$ & $1520\,\mathrm{ms}$ & $4.26\times$ ($1{,}008\,\mathrm{GB/s}$) \\
    \rowcolor{yellow!10}
    \textbf{\textsc{RTX PRO 6000}} & \textbf{\textsc{Lumine~2} FP8 + MTP} & $\mathbf{136\text{--}205\,\mathrm{ms}}$ & $\mathbf{552\,\mathrm{ms}}$ & $\mathbf{12.7\times}$ (\textbf{accept $\mathbf{2.22}$}) \\
    \bottomrule
  \end{tabular}%
  }
  \vspace{-2.8mm}
\end{table}

\cref{fig:latency} and \cref{tab:latency_hw} answer \textbf{Q4}: resetting $\mathcal{H}_t$ on numeric intent/gripper transitions eliminates $117\,\mathrm{cm}$ runaway ascent while cutting thinking rate to $14.3\%$, and FP8 + native MTP ($k=2$) reaches $591\,\mathrm{ms}$ on edge \textsc{Spark GB10}, fits a single $24\,\mathrm{GB}$ \textsc{RTX 4090}, and achieves $\mathbf{12.7\times}$ speedup ($136\text{--}205\,\mathrm{ms}$, accept $2.22$) on \textsc{RTX PRO 6000}. Because our entire pipeline uses zero privileged simulator state, physical deployment on \textsc{Robot1} directly reuses live \textsc{RealSense D405/D435} streams or distills HUD-stripped rollouts into visuomotor students~\citep{chen2020learning} with zero human teleoperation.

\section{Limitations and Conclusion}
\label{sec:conclusion}

\paragraph{Limitations.}
While load-aware EMA smoothing resolves most $5\,\mathrm{Hz}$ carry slips, inserting slender bottles into tight horizontal racks (\texttt{G-T9}) or multi-step drawer-then-place sequences (\texttt{G-T3}) remains bounded by discrete $200\,\mathrm{ms}$ OSC stiffness and specular/transparent RGB-D noise, motivating $30\,\mathrm{Hz}$ impedance compliance and stereo depth completion.

\paragraph{Conclusion.}
We showed that pretrained 3D PC video game foundation agents are already strong zero-shot robot controllers once bridged through a gamified embodiment interface. Uniting a state-machine-free 3-primitive Visual Quest Compiler, see-through dual-RGB-D 3A chase-cam synthesis, prefix-cached button-prompt AR-HUDs, non-blocking fast/slow cognition with $12.7\times$ native MTP decoding, and load-aware smooth actuation, \method{} clears 4-stage shelf restocking on 10-DoF \textsc{Robot1} and reaches $\mathbf{90.0\%}$ \textsc{LIBERO-Spatial}, $\mathbf{70.0\%}$ \textsc{LIBERO-Object}, and $\mathbf{50.0\%}$ \textsc{LIBERO-Goal} \textbf{entirely zero-training and zero-privileged} across $1{,}147$ episodes---establishing human gameplay pretraining as an immediately actionable foundation for robotics.

\section*{Impact Statement}
\label{sec:impact}

This paper studies zero-shot transfer from open-weights video game foundation models to safety-gated robotic manipulation. Eliminating large-scale physical teleoperation during initial policy bring-up while enforcing whole-body collision rollback gates, bounded gripper forces ($\le 12.0\,\mathrm{N}$), and workspace-clamped supervision lowers barriers to safe robotic prototyping. Societal considerations align with general advances in service and retail automation.

\bibliography{references}
\bibliographystyle{icml2026}

\newpage
\appendix
\onecolumn

\section{Implementation Details and Physical Parameters}
\label{app:details}

\cref{tab:app_params} summarizes all simulation, Visual Quest Compiler, viewport synthesis, System-1/System-2 serving, and actuation hyperparameters across 10-DoF \textsc{Robot1} and 7-DoF \textsc{LIBERO}.

\begin{table}[!htbp]
  \centering
  \caption{\textbf{Unified pipeline hyperparameters across \textsc{Robot1} and \textsc{LIBERO} in \method{}.}}
  \label{tab:app_params}
  \vskip 0.06in
  \resizebox{\textwidth}{!}{%
  \begin{tabular}{ll}
    \toprule
    Stage / Parameter & Value \\
    \midrule
    Stage~I Visual Quest Compiler & Frontier VLM symbolic graph (\texttt{pick\_place}, \texttt{push}, \texttt{pull}; SHA256 cached, $0$ $t=0$ detector) + Meta \textsc{BoxerNet} 3D OBB \\
    Stage~I Surface \& Wrist Calibration & 3D-XY-filtered $[z_{\mathrm{base}}, z_{\mathrm{top}}]$ ($\le 6\,\mathrm{cm}$) + $4.5\,\mathrm{cm}$ finger clearance ($z_{\mathrm{top}}-3.8\,\mathrm{cm}$) + targeted-noun wrist refine \\
    Stage~I Local Zero-Action Option & \textsc{NeuralHUDNet-v2} ($5.2\mathrm{M}$ FiLM-FPN, $2\,\mathrm{min}$ on $2{,}250$ disjoint RGB-D frames, $0$ actions) \\
    Stage~II See-Through 3A Chase-Cam & $\mathbf{p}_{\mathrm{cam}} = \mathbf{p}_{\mathrm{eef}} - 0.30\hat{\mathbf{f}} + 0.24\hat{\mathbf{z}}$, $\mathrm{FOV}_y = 62^\circ$, $800\times 450$ 2-pass splatting ($25\text{--}44\,\mathrm{ms}$ CPU) \\
    Stage~II \textsc{Robot1} Ego + PiP & Shoulder $[-0.21, 0, +0.065]\,\mathrm{m}$ ($\mathrm{FOV}_y = 56^\circ$, $800\times 450$) + $30\%$ bottom-left Mouth/Wrist PiP \\
    Stage~III System-1 Motor Reflex & Frozen \textsc{Lumine~2} (9B), W8A8 FP8 + Qwen3.5 15-layer MTP ($k=2$), temp $0.1\text{--}0.3$, $\mathrm{top\_p}=0.9$ \\
    Stage~III Numeric Boundary Reset & Window $H = 4$ (thoughts stripped); reset on numeric $\sigma_t$ or gripper flip \\
    Stage~III System-2 Quest Replanner & Non-blocking async VLM ($0\,\mathrm{ms}$ motor stall); workspace-clamped \texttt{detour}/\texttt{shift}/\texttt{rebox}/\texttt{regraph} \\
    Stage~IV \textsc{Robot1} 10-DoF IK & $5 \times 40\,\mathrm{ms} = 200\,\mathrm{ms}$; $|f_L|, |f_R| \le 12.0\,\mathrm{N}$; $\delta_{\mathrm{self}} = 0.2\,\mathrm{mm}$, $\delta_{\mathrm{env}} = 3.0\text{--}3.5\,\mathrm{mm}$ \\
    Stage~IV \textsc{LIBERO} 7-DoF OSC & $4 \times 50\,\mathrm{ms} = 200\,\mathrm{ms}$ (slices $[0\cup 1, 2, 3\cup 4, 5]$); \texttt{Z/C} wrist yaw; load-aware carry EMA ($\alpha=0.62$, speed $0.44$) \\
    \bottomrule
  \end{tabular}%
  }
\end{table}

\section{Prompt Architecture and Multi-Environment Specifications}
\label{app:prompt_scenes}

\begin{figure*}[!htbp]
  \centering
  \includegraphics[width=0.98\textwidth]{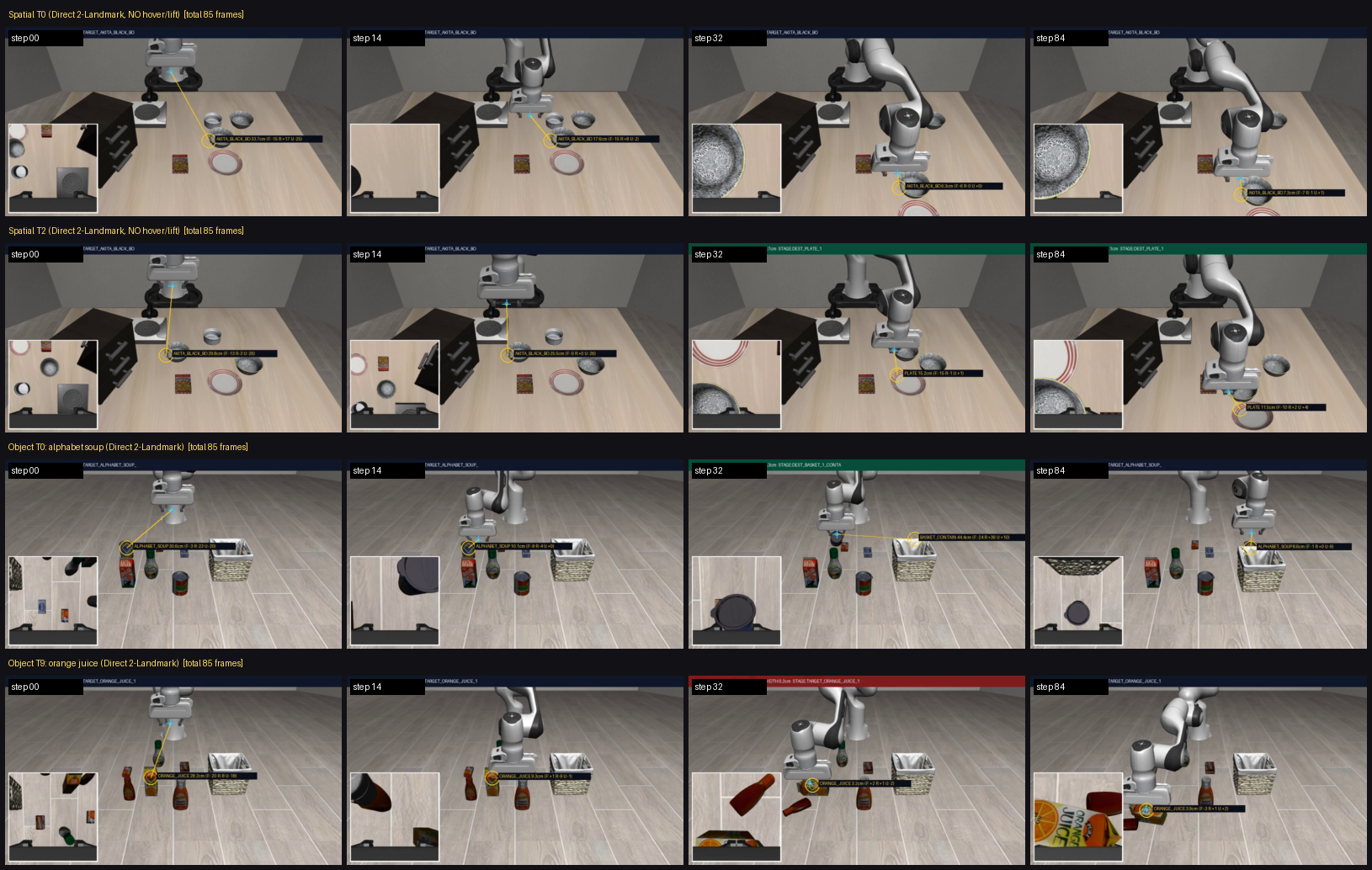}
  \vspace{-2mm}
  \caption{\textbf{Visual Failure Analysis of Direct 2-Landmark Control (Ablating Stage~I Clearance Waypoints) on \textsc{LIBERO}.} Without clearance anchors in $\mathcal{W}$, frozen \textsc{Lumine~2} dives diagonally to tabletop height and bulldozes bowls (\textsc{Spatial T0}), drags grasped bowls into plate rims (\textsc{Spatial T2}), crashes held cans into the $12\,\mathrm{cm}$ basket wall (\textsc{Object T0}), and knocks over upright bottles (\textsc{Object T9}), dropping Oracle success from $68.0\% / 65.0\%$ to $10.0\% / 0.0\%$.}
  \label{fig:libero_direct_ablation}
\end{figure*}

To preserve $100\%$ KV prefix-cache hit rates in vLLM while respecting \textsc{Lumine~2}'s pretraining distribution, the \texttt{system} message retains the unmodified \textsc{Lumine~2} system header and places robot keybindings (\texttt{W/S/A/D/Q/E/Shift}, wrist yaw \texttt{Z/C}, idempotent \texttt{F/LB}=close, \texttt{G}=open) in the game-description footer, while appending button-prompt telemetry $u_t$ to each \texttt{user} frame. \cref{tab:app_scenes} summarizes all eight interactive manipulation suites/benchmarks evaluated with \method{}, and \cref{fig:libero_direct_ablation} visualizes the four failure modes when Stage~I clearance waypoints are ablated.

\begin{table}[!htbp]
  \centering
  \caption{\textbf{Summary of interactive manipulation suites evaluated with \method{} ($1{,}147$ \textsc{LIBERO} episodes + 5 \textsc{Robot1} stations).}}
  \label{tab:app_scenes}
  \vskip 0.06in
  \resizebox{\textwidth}{!}{%
  \begin{tabular}{llp{9.2cm}}
    \toprule
    Suite / Environment & Embodiment & Physical Manipulation Sequence \& Acceptance Criteria \\
    \midrule
    \texttt{open\_low\_table} & 10-DoF \textsc{Robot1} & Approach central Sprite bottle ($z=30.5\,\mathrm{cm}$), align between pads, close jaw ($\neg\text{end\_stop}$), lift $\Delta z \ge 12\,\mathrm{cm}$, and hold stably for $3$ macro-steps. \\
    \texttt{double\_shelf} & 10-DoF \textsc{Robot1} & 4-Stage Constrained: (1) Grasp lower-shelf bottle ($z=22.9\,\mathrm{cm}$) between adjacent cans/cartons; (2) Retract via \texttt{S} past upper overhang; (3) Ascend above $50.5\,\mathrm{cm}$ and insert into green slot; (4) Release via \texttt{G} and settle upright ($z=58.3\,\mathrm{cm}$). \\
    \texttt{cafe / laundry / workshop} & 10-DoF \textsc{Robot1} & Multi-stage tool/articulated stations: espresso cup sleeve grasp \& brew button; washing-machine door pull \& load; pump filter extraction \& replacement. \\
    \textsc{LIBERO-Spatial} (10 tasks) & 7-DoF Franka & Disambiguate identical \texttt{akita\_black\_bowl} instances strictly via 3D spatial relations (\emph{between plate and ramekin}, \emph{on cookie box}, \emph{on stove}, \emph{in top drawer}, etc.) and place onto target plate ($\mathbf{90.0\%}$ zero-training SR). \\
    \textsc{LIBERO-Object} (10 objects) & 7-DoF Franka & Identify target grocery product among clutter (\emph{alphabet soup, cream cheese, salad dressing, bbq sauce, ketchup, tomato sauce, butter, milk, chocolate pudding, orange juice}), lift clear, and place into $12\,\mathrm{cm}$ basket ($\mathbf{70.0\%}$ across $30$ eps). \\
    \textsc{LIBERO-Goal} (10 tasks) & 7-DoF Franka & Heterogeneous multi-skill suite sharing identical objects: articulated drawer opening (\texttt{T0, T3}), planar pushing (\texttt{T5}), rotary stove lever activation (\texttt{T7}), tall wine-bottle cabinet/rack placement (\texttt{T2, T9}), and precision pick-place (\texttt{T1, T4, T6, T8}) ($\mathbf{50.0\%}$ zero-state-machine SR). \\
    \bottomrule
  \end{tabular}%
  }
\end{table}

\end{document}